\ifdefined\XeTeXversion\else\pdfoutput=1\fi
\documentclass[11pt]{article}

\usepackage[margin=1in]{geometry}
\usepackage[utf8]{inputenc}
\usepackage[T1]{fontenc}
\usepackage{microtype}
\usepackage{amsmath,amssymb}
\usepackage{booktabs}
\usepackage{xcolor}
\usepackage{graphicx}
\usepackage{hyperref}

\hypersetup{
  colorlinks=true,
  linkcolor=blue!60!black,
  citecolor=blue!60!black,
  urlcolor=blue!60!black
}

\title{\textbf{BitExact LLM: Cross-Hardware Bit-Identical BF16 Inference with Cryptographic Execution Receipts}}
\author{
  Yu Mao \\
  \url{https://mynotwo.github.io/} \\
  Code: \url{https://github.com/mynotwo/bitexact-llm}
}
\date{December 2026}

\begin{document}
\maketitle

\begin{abstract}
Standard large language model (LLM) inference drifts when batch size, KV-cache layout, kernel selection, or GPU hardware changes because IEEE-754 floating-point addition is non-associative. Even batch-invariant floating-point kernels pin reduction schedules within a single GPU family and software stack rather than guaranteeing identical outputs across different GPUs and CPUs. We present \textbf{BitExact LLM}, an execution engine and verification framework that turns cross-hardware reproducibility into an explicit, auditable contract. BitExact decomposes unmodified BFloat16 (BF16) weights bit-for-bit into three signed 8-bit integer limbs plus a sparse residual, executes linear projections and transformer nonlinearities using overflow-checked fixed-point and integer arithmetic, and samples tokens with a deterministic integer Gumbel-max rule. Every generation emits a compact ($\sim$2.5--3.7~KB) float-free \texttt{bitexact.receipt.v1} attestation (with optional Ed25519 signature over an RFC~6962 SHA-256 Merkle root of per-token \texttt{int64} logit digests), paired with \texttt{bitexact.trace.v1} layer commitments ($O(\log L)$ interactive bisection bounds and $O(1)$ single-layer dispute replay when supplied a committed \texttt{int64} witness tensor) and an append-only SHA-256 hash-chained SQLite WORM ledger. Across seven unmodified public checkpoints (\texttt{Llama-3.2-1B}, \texttt{Llama-3.1-8B}, \texttt{Qwen2.5-1.5B/7B-Instruct}, and \texttt{Qwen3-1.7B/4B-Instruct-2507/8B}), BitExact reconstructs BF16 weights bit-for-bit, achieves 0-bit logit and token divergence across H100 Triton, H100 cuBLAS, and x86\_64 CPU in single-pass prefill verification, and stays $137\times$ to $5{,}015\times$ closer in mean logit error to the FP32 reference than standard BF16 inference (100.0\% top-1 agreement across all checked positions). We also report measured throughput trade-offs honestly, including standalone eager decode rates (2.57--7.14~tok/s on H100), historical vLLM plugin measurements, and formal arithmetic lower bounds explaining why exact 22-bit integer execution cannot reach batch-invariant BF16 parity via limb reduction alone.
\end{abstract}

\section{Introduction}

Pinning a random seed and setting sampling temperature to zero does not make LLM serving reproducible. Production serving engines dynamically batch requests, pad sequences, reuse paged KV-cache blocks, and dispatch different reduction kernels depending on batch size and hardware architecture \cite{kwon2023vllm,he2025nondeterminism}. Because IEEE-754 floating-point addition is non-associative, changing the summation order introduces small numerical perturbations that amplify across transformer layers and eventually flip discrete token selections.

Recent batch-invariant floating-point implementations fix reduction schedules inside Triton kernels to eliminate batch-dependent drift on a single GPU architecture and compiler stack \cite{he2025nondeterminism}. However, batch invariance on one GPU type does not establish agreement across different accelerators (such as H100, H800, and L20), between GPU and CPU verifiers, or between different linear-algebra backends (Triton versus cuBLAS). Meanwhile, downstream applications---including regulated compliance auditing, multi-vendor compute verification, reinforcement-learning rollout comparison, and neural lossless compression \cite{mao2022trace}---increasingly require an independent auditor to verify that a remote endpoint executed a declared model on an exact prompt without re-running expensive autoregressive decoding.

\begin{figure}[t]
\centering
\includegraphics[width=\textwidth]{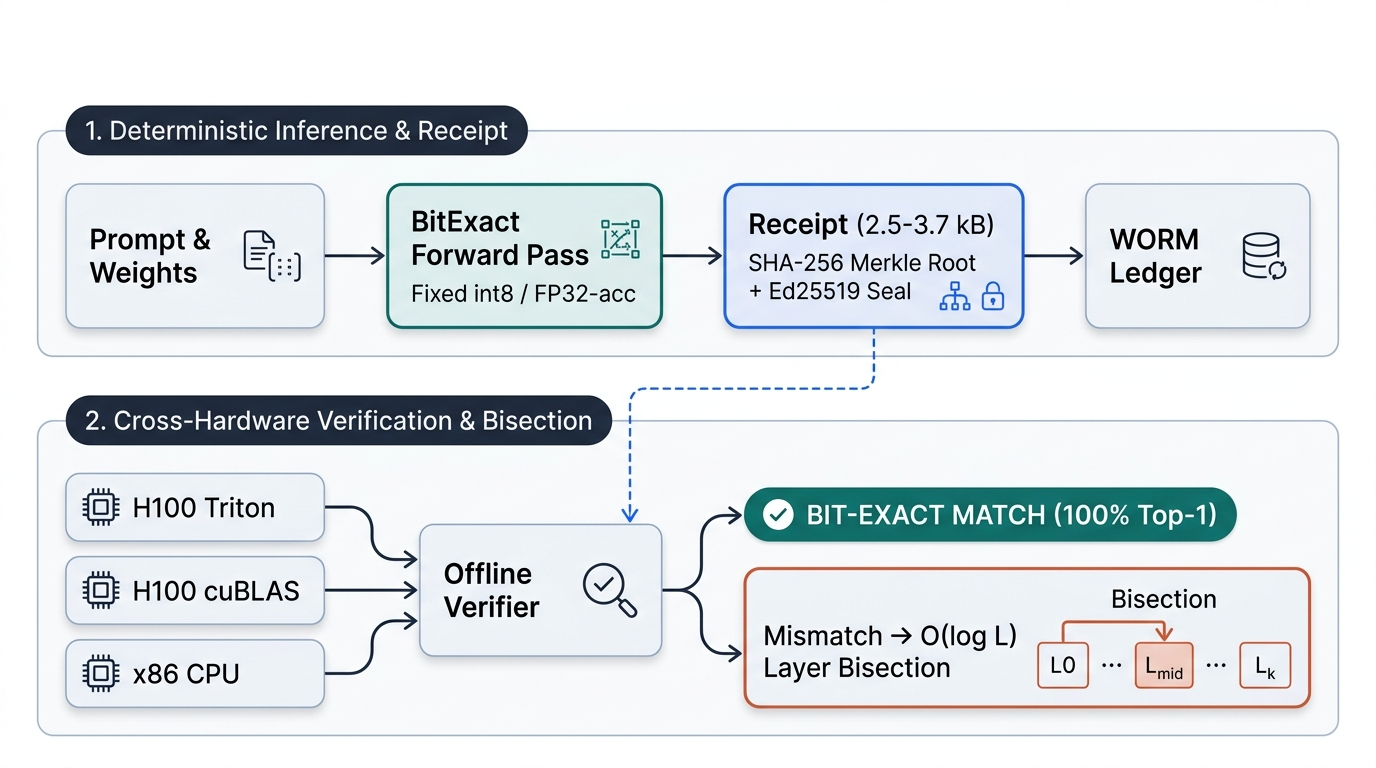}
\caption{Overview of BitExact LLM. Deterministic inference emits a compact float-free receipt hashed into an RFC~6962 Merkle root with optional Ed25519 attestation and WORM logging, enabling single-pass cross-hardware verification across H100 Triton, H100 cuBLAS, and x86\_64 CPU as well as per-layer dispute localization.}
\label{fig:arch}
\end{figure}

We build \textbf{BitExact LLM} to make cross-hardware bitwise reproducibility an inspectable system contract rather than a best-effort heuristic (Figure~\ref{fig:arch}). BitExact separates three responsibilities:
\begin{enumerate}
  \item \textbf{Bit-exact weight decomposition and integer arithmetic.} Unmodified BF16 linear weights are decomposed losslessly into integer limbs and sparse residuals, and all forward stages (RMSNorm \cite{zhang2019rmsnorm}, RoPE \cite{su2021roformer}, attention, SwiGLU/SiLU \cite{shazeer2020glu}, and sampling) follow deterministic integer rules whose intermediate bounds are explicitly specified and runtime-checked.
  \item \textbf{Compact cryptographic execution receipts and dispute arbitration.} Inference emits a float-free \texttt{bitexact.receipt.v1} JSON receipt ($\sim$2.5--3.7~KB) combining optional Ed25519 signatures \cite{rfc8032} with an RFC~6962 SHA-256 Merkle root \cite{rfc6962} over per-token \texttt{int64} logit digests. Any auditor with the constants file can verify the full generation in a single teacher-forced prefill pass on another GPU or CPU, or adjudicate a disagreement via \texttt{bitexact.trace.v1} stage commitments ($O(\log L)$ interactive bisection depth, with $O(1)$ single-layer replay when given the committed \texttt{int64} input witness).
  \item \textbf{Honest scope and arithmetic ceilings.} We separate verified current-\texttt{main} exact-mode BF16 results from our historical offline vLLM plugin paths (\texttt{int8} and pre-guard plugin \texttt{exact}), document unflagged bounds and guard revisions explicitly, and prove an Amdahl-style arithmetic ceiling under proportional GEMM scaling.
\end{enumerate}

\section{Exact Integer Execution Contract}

\subsection{Bit-Exact BF16 Weight Decomposition}

Standard integer quantization discards low-order mantissa information. In BitExact \texttt{exact} mode, every BF16 weight row $w \in \text{bf16}^K$ is converted once offline into a Safetensors artifact (\texttt{bitexact.constants.v1}, zero pickle; legacy \texttt{.pt} pickle loading remains an opt-out fallback via \texttt{allow\_legacy\_pickle=False} for untrusted inputs) via:
\begin{equation}
  w_k = W_k \cdot 2^{g} + R_k \cdot 2^{g - d},
\end{equation}
where $W_k \in \mathbb{Z}$ satisfies $|W_k| \le L_3 = 8{,}355{,}711$ (three signed radix-256 digits $b_{k,0}, b_{k,1} \in [-128, 127]$ and $|b_{k,2}| \le 127$), $g$ and $d$ are per-row integer exponents with $0 \le d \le 30$, and $|R_k| < 2^{30}$ captures rare outlier residuals exactly in \texttt{float64} rational arithmetic. Across all seven evaluated checkpoints (Section~\ref{sec:eval}), BF16 weight reconstruction satisfies \texttt{all\_same\_bits=True} and \texttt{all\_same\_val=True}. The sole non-BF16 input table is the token embedding matrix, whose entries are rounded half-up to $2^{-24}$ (error at most $2^{-25}$). RoPE, $2^{-f}$, and $\ln$ lookup tables are generated once in \texttt{float64} and hashed inside \texttt{constants\_sha256}, so cross-device identity depends on sharing a verified constants file rather than invoking platform transcendental math libraries at runtime.

\subsection{Order-Independent Reductions Across Backends}

Activations entering each linear layer are quantized per row with a power-of-two scale to integers $q \in \mathbb{Z}^K$ with $|q_k| \le 2^{22}$ (three signed radix-256 limbs $a_{k,0}, a_{k,1} \in [-128, 127]$ and $|a_{k,2}| \le 64$). Writing $q_k = \sum_{i=0}^{2} a_{k,i} 256^i$ and $W_k = \sum_{j=0}^{2} b_{k,j} 256^j$, the integer dot product is:
\begin{equation}
  T = \sum_{k=1}^{K} q_k W_k = \sum_{s=0}^{4} c_s 2^{8s}, \qquad
  c_s = \sum_{k=1}^{K} \sum_{i+j=s} a_{k,i} b_{k,j}.
\end{equation}
Because $|a_{k,2}| \le 64$ and $|b_{k,2}| \le 127$, the tightest grouped partial sum ($s=2$) satisfies $|c_s| \le (128\cdot 127 + 128\cdot 128 + 64\cdot 128)K = 40{,}832 K$, fitting strictly inside signed \texttt{int32} for all $K \le 52{,}593$ in the fused Triton kernel. In stacked-limb \texttt{torch.\_int\_mm} and cuBLAS paths, each individual digit-pair GEMM $p_{i,j} = \sum_{k=1}^K a_{k,i} b_{k,j}$ satisfies $|p_{i,j}| \le 16{,}384 K$, fitting in signed \texttt{int32} up to $K \le 131{,}071$ before $\sum_{i+j=s} p_{i,j}$ is accumulated in \texttt{int64}. On x86\_64 and Apple Silicon CPUs, the engine accumulates one digit of $q$ against $W$ in IEEE-754 \texttt{float64}; because $128 K L_3 \le 2^{53}$ holds for $K \le 8.4 \times 10^6$, every intermediate integer sum is exactly representable in \texttt{float64} regardless of BLAS summation order or FMA contraction.

Following the limb GEMM, the sparse residual contribution $B = \sum_k q_k R_k$ (sharing per-row exponent $2^{g-d}$) is combined with $T$ in two-word \texttt{int64} arithmetic and rounded once half-up to the stage fixed-point grid. Every transformer stage---embedding gather, \texttt{int64} RMSNorm \cite{zhang2019rmsnorm} with exact integer square root and long division, per-row power-of-two quantization, RoPE \cite{su2021roformer}, causal integer attention (masked keys zeroed prior to reduction, split keys combined with \texttt{int64} atomic maxima and additions), SwiGLU/SiLU \cite{shazeer2020glu} lookup/scaling, and residual addition---is \emph{request-causal}: token $t$ of request $r$ depends only on positions $\le t$ of request $r$ and the immutable constants.

\subsection{Deterministic Sampling and Grammar Constraints}

BitExact replaces floating-point sampling with integer \texttt{top\_k}, integer \texttt{top\_p} (rational threshold \texttt{top\_p\_num/top\_p\_den}), rational temperature $t_n / t_d$ (nearest rational with denominator $\le 100$), and tie-free PCG64 \cite{oneill2014pcg} Gumbel-max \cite{maddison2014astar} selection keyed by \texttt{(seed, token\_index)}. For structured agent and tool-calling workloads, a zero-torch incremental constraint engine enforces top-level JSON object syntax, a non-backtracking root-property JSON Schema subset (full-document validation for range/required bounds), and OpenAI tool-call \texttt{\{name, arguments\}} envelopes---constraining \texttt{name} to declared functions and committing \texttt{constraint\_sha256} inside the execution receipt while leaving per-tool \texttt{parameters} schemas to prompt instruction and post-validation.

\section{Cryptographic Attestation, Ledger, and Bisection}

\subsection{Zero-Torch Receipt Checks (\texttt{bitexact.receipt.v1})}

To allow lightweight auditors and client backends to inspect and cryptographically check receipts without importing PyTorch or requiring GPU hardware, the top-level \texttt{bitexact} package avoids importing \texttt{torch} by default (while mathematical execution replay in \texttt{verify\_receipt} imports \texttt{torch}). Each generation emits a canonical UTF-8 JSON receipt (sorted keys, compact separators, floating-point values strictly forbidden) containing:
\begin{itemize}
  \item model and provenance identifiers (\texttt{model\_id}, \texttt{arch}, \texttt{mode}, \texttt{weights\_sha256}, \texttt{constants\_sha256}, \texttt{constants\_schema});
  \item packed \texttt{uint32} prompt digest (\texttt{prompt\_sha256}, supporting prompt redaction via \texttt{redact\_prompt=True}), optional \texttt{constraint\_sha256}, exact rational sampling parameters, generated token IDs, and an RFC~6962 \cite{rfc6962} domain-separated SHA-256 Merkle root commitment over per-token \texttt{int64} logit row hashes (\texttt{logits\_row\_hashes} omitted by default);
  \item an optional Ed25519 signature \cite{rfc8032} over the domain-separated payload \texttt{bitexact.\allowbreak receipt.\allowbreak v1\textbackslash x00} plus canonical receipt bytes (enforced during verification when \texttt{require\_signature=True} or \texttt{expected\_pubkey\_hex} is supplied; unsigned local receipts pass schema validation with \texttt{signature\_verified=False}).
\end{itemize}
Zero-torch verification (\texttt{cryptography} only) validates receipt schema, Merkle root consistency, Ed25519 signatures, and ledger chains. Full execution verification replays all prompt and generated tokens in \emph{one single teacher-forced prefill pass} via \texttt{/v1/verify} or \texttt{bitexact verify}, returning \texttt{VERIFIED} or a typed failure verdict (\texttt{INVALID\_SCHEMA}, \texttt{INVALID\_SIGNATURE}, \texttt{PROMPT\_MISSING}, \texttt{CONSTANTS\_MISMATCH}, \texttt{LOGITS\_MISMATCH}, \texttt{TOKEN\_MISMATCH}, or \texttt{OVERFLOW\_DETECTED}).

\subsection{WORM Compliance Ledger and Layer Bisection}

For regulated deployments, \texttt{bitexact serve --ledger} appends each receipt into a SQLite write-once-read-many (WORM) ledger chained by SHA-256 over canonical entry payloads (\texttt{prev\_entry\_hash} starting from $64$ zeros; \texttt{verify\_chain} accepts \texttt{require\_signatures=True} for signed-only chains), optionally linking multi-step agent turns via \texttt{session\_id} and \texttt{parent\_receipt\_hash}, and exports standalone compliance bundles for regulatory profiles (\texttt{eu-ai-act-art12}, \texttt{sr-26-2}, \texttt{hipaa}, \texttt{general}). Because receipts store only the final output Merkle root, on a receipt disagreement prover and challenger generate per-stage \texttt{bitexact.trace.v1} \texttt{int64} residual state hashes across the $L+2$ stages; \texttt{bitexact bisect} performs a prefix check to pinpoint the earliest diverging stage (a causal binary-search protocol over hashes requires $\lceil \log_2(L+2)\rceil$ rounds). Given the committed \texttt{int64} witness tensor \texttt{x\_in} at that stage boundary, \texttt{arbitrate\_dispute} adjudicates fault via $O(1)$ single-layer replay against a minimal single-layer KV cache (falling back to full prefill reconstruction when \texttt{x\_in} is omitted).

\section{Experimental Evaluation}
\label{sec:eval}

We distinguish two verified evidence sets in the repository: (1) current \texttt{main} multi-model cross-hardware verification across seven public BF16 checkpoints (\texttt{docs/MULTIMODEL\_RESULTS.md}), and (2) historical H800, L20, Apple M4 Pro, and vLLM \texttt{int8} plugin measurements recorded prior to recent linear-epilogue guard additions (\texttt{docs/RESULTS.md}).

\subsection{Seven-Model Cross-Hardware Verification and Fidelity}

Table~\ref{tab:multimodel} summarizes end-to-end verification across seven unmodified Hugging Face checkpoints spanning Llama~3 \cite{dubey2024llama3}, Qwen2.5 \cite{yang2024qwen25}, and Qwen3 \cite{yang2025qwen3}. The producer runs on NVIDIA H100 80GB HBM3 with custom 3-limb split-K Triton kernels (\texttt{gemm="triton"}), issuing 2,486--3,675~B receipts under \texttt{temperature=0.7}, \texttt{top\_k=40}, \texttt{top\_p=0.9} (32 generated tokens on 1B--1.7B models yielding 3,666--3,675~B receipts vs.\ 16 tokens on 4B--8B models yielding 2,486--2,504~B receipts). Both cross-backend H100 cuBLAS (\texttt{torch.\_int\_mm}, 3/3 prompts at 32--64 tokens) and cross-architecture x86\_64 CPU (\texttt{cpu\_lazy=True}, \texttt{float64} limb GEMM) verifiers return \texttt{VERIFIED} in a single prefill pass on every tested prompt, while tampering with either the signature or any generated token yields \texttt{INVALID\_SIGNATURE} and \texttt{TOKEN\_MISMATCH}.

\begin{table}[t]
\centering
\caption{End-to-end cross-hardware verification across seven unmodified BF16 checkpoints (\texttt{exact} mode). Every run achieves bit-exact BF16 reconstruction (\texttt{all\_same\_bits=True}), 100\% \texttt{VERIFIED} across both cross-backend H100 cuBLAS (3/3 prompts, 32--64~tok) and x86\_64 CPU, and passes tamper checks.}
\label{tab:multimodel}
\footnotesize
\setlength{\tabcolsep}{4.5pt}
\begin{tabular}{@{}lcrrrrr@{}}
\toprule
Model & Arch & Layers/$D$/$FF$ & H100 cuBLAS (ms) & x86 CPU (ms / tok) & Receipt & Chat+Verify$^\dagger$ \\
\midrule
Llama-3.2-1B & \texttt{llama} & 16/2048/8192 & 284.0--320.8 & 6,829 / 32 & 3,671~B & 173.2~ms \\
Llama-3.1-8B & \texttt{llama} & 32/4096/14336 & 374.5--566.5 & 24,934 / 16 & 2,486~B & 309.8~ms \\
Qwen2.5-1.5B-Inst & \texttt{qwen2} & 28/1536/8960 & 407.1--4,103.3$^*$ & 6,844 / 32 & 3,675~B & 2,447.4~ms \\
Qwen2.5-7B-Inst & \texttt{qwen2} & 28/3584/18944 & 334.8--415.6 & 30,574 / 16 & 2,501~B & 276.2~ms \\
Qwen3-1.7B & \texttt{qwen3} & 28/2048/6144 & 474.5--529.8 & 7,690 / 32 & 3,666~B & 377.1~ms \\
Qwen3-4B-Inst-2507 & \texttt{qwen3} & 36/2560/9728 & 501.7--644.3 & 17,708 / 16 & 2,504~B & 600.2~ms \\
Qwen3-8B & \texttt{qwen3} & 36/4096/12288 & 499.4--695.2 & 24,480 / 16 & 2,490~B & 412.3~ms \\
\bottomrule
\end{tabular}
\vspace{2pt}
{\footnotesize $^*$Prompt~1 (64~tok) included one-time \texttt{torch.\_int\_mm} shape autotuning (4,103.26~ms); Prompts~0 and~2 verified in 411.57~ms and 407.11~ms. $^\dagger$Combined \texttt{/v1/chat/completions} + \texttt{/v1/verify} HTTP check (\texttt{VERIFIED} across all 7 models).}
\end{table}

Testing production checkpoints uncovered two architectural integer-headroom regimes handled without relaxing overflow checks: (i) \texttt{Qwen2.5} carries \texttt{k\_proj.bias} magnitudes up to $414.0$ ($316.0$ in 1.5B, $414.0$ in 7B), handled via \texttt{int64} \texttt{bqkv} storage, \texttt{qk\_shift=4} pre-RoPE right shifts, and KV fractional bit widths $(f_k=13, f_v=16)$; and (ii) \texttt{Qwen3} pairs per-head \texttt{k\_norm.weight} up to $68.0$ (post-norm $k$ up to $347.9$, $v$ up to $206.2$) with MLP intermediate magnitudes $|z_{\text{gate}}|\approx 162, |z_{\text{up}}|\approx 200$, handled via $(f_k=12, f_v=13, \texttt{qk\_shift}=4, \texttt{silu\_shift}=4)$ while keeping \texttt{llama} $(f_k=17, f_v=19)$ unaltered.

\begin{figure}[t]
\centering
\includegraphics[width=\textwidth]{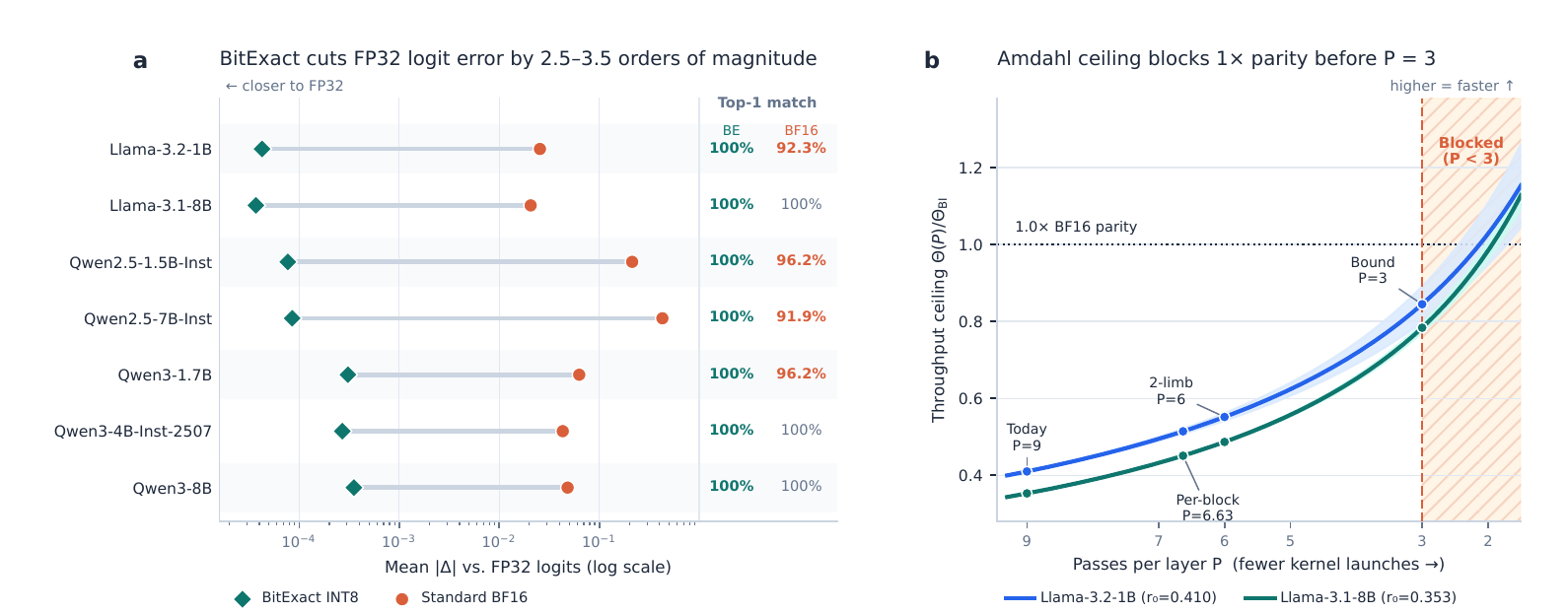}
\caption{Numerical fidelity vs.\ FP32 and fixed-layout Amdahl ceiling. (a)~Mean logit error ($n = 36\text{--}53$ positions per model across 7 public BF16 checkpoints, TF32 off) alongside top-1 agreement rates. (b)~Throughput ceiling ratio $\Theta(P)/\Theta_{\text{BI}}$ under Assumption~M1 across H800 plugin \texttt{exact} benchmarks ($r_0 = 0.410$ on Llama-3.2-1B, $r_0 = 0.353$ on Llama-3.1-8B); shaded bands span prefill and decode GEMM fractions $f$, and the general fixed-layout counting bound ($P \ge 3$) blocks $1.0\times$ parity.}
\label{fig:fidelity}
\end{figure}

Table~\ref{tab:fidelity} and Figure~\ref{fig:fidelity} compare output logits against an eager FP32 reference (TF32 disabled). Because BitExact preserves BF16 weights exactly and accumulates in integer arithmetic rather than BF16, its mean $|\Delta\text{logit}|$ deviation stays $137\times$ to $5{,}015\times$ smaller than native BF16 inference, achieving 100.0\% top-1 agreement across every tested position (compared to 91.9\%--100.0\% for standard BF16; max $|\Delta\text{logit}|$ stays $74.6\times$ to $3{,}978\times$ smaller).

\begin{table}[t]
\centering
\caption{Numerical fidelity against Hugging Face FP32 (\texttt{attn\_implementation="eager"}, TF32 off). BitExact achieves 100.0\% argmax agreement on all 7 checkpoints.}
\label{tab:fidelity}
\small
\begin{tabular}{@{}lrrrrrrr@{}}
\toprule
Model & Pos & \multicolumn{3}{c}{BitExact vs.\ FP32} & \multicolumn{3}{c}{Standard BF16 vs.\ FP32} \\
\cmidrule(lr){3-5} \cmidrule(lr){6-8}
 & & Mean $|\Delta|$ & Max $|\Delta|$ & Top-1 & Mean $|\Delta|$ & Max $|\Delta|$ & Top-1 \\
\midrule
Llama-3.2-1B & 52 & $4.26\times 10^{-5}$ & $3.94\times 10^{-4}$ & 100.0\% & $2.55\times 10^{-2}$ & 0.208 & 92.3\% \\
Llama-3.1-8B & 36 & $3.70\times 10^{-5}$ & $4.26\times 10^{-4}$ & 100.0\% & $2.06\times 10^{-2}$ & 0.260 & 100.0\% \\
Qwen2.5-1.5B-Inst & 53 & $7.70\times 10^{-5}$ & $3.77\times 10^{-3}$ & 100.0\% & $2.13\times 10^{-1}$ & 3.897 & 96.2\% \\
Qwen2.5-7B-Inst & 37 & $8.52\times 10^{-5}$ & $1.44\times 10^{-3}$ & 100.0\% & $4.27\times 10^{-1}$ & 5.728 & 91.9\% \\
Qwen3-1.7B & 53 & $3.07\times 10^{-4}$ & $3.26\times 10^{-3}$ & 100.0\% & $6.30\times 10^{-2}$ & 3.028 & 96.2\% \\
Qwen3-4B-Inst-2507 & 37 & $2.70\times 10^{-4}$ & $4.07\times 10^{-3}$ & 100.0\% & $4.31\times 10^{-2}$ & 0.763 & 100.0\% \\
Qwen3-8B & 37 & $3.52\times 10^{-4}$ & $9.67\times 10^{-3}$ & 100.0\% & $4.82\times 10^{-2}$ & 0.721 & 100.0\% \\
\bottomrule
\end{tabular}
\end{table}

\subsection{Historical Multi-Device Checks, Throughput, and Arithmetic Ceiling}

In historical pre-guard measurements on \texttt{Llama-3.2-1B} (3,696 generated positions across 16 samples at $T=0.7$) and \texttt{Llama-3.1-8B} (595 positions across 8 texts), BitExact \texttt{exact} mode recorded zero differing logit hashes and zero differing sampled tokens across H800 (Triton, cuBLAS, \texttt{torch.compile}, batch~1/8, incremental KV cache), H100 (Triton, \texttt{torch.compile}), NVIDIA L20 (\texttt{sm\_89}, 512 and 595 positions; padded batch-4 untested), x86\_64 Xeon~8457C CPU (full 3,696 on 1B; full 595 eager and 113 incremental KV-cache positions on 8B), and Apple M4 Pro CPU (constants built on x86, 512/198 incremental positions on 8B).

Standalone eager \texttt{bitexact serve} trades peak concurrency for zero-bit determinism, measuring 6.30--7.14~tok/s on \texttt{Llama-3.2-1B}, 3.46--4.06~tok/s on \texttt{Llama-3.1-8B}, 3.87--4.43~tok/s on \texttt{Qwen2.5-7B-Instruct}, and 2.57--2.85~tok/s on \texttt{Qwen3-8B} on H100. For high-throughput offline serving across \texttt{sm\_90} GPUs (H100/H800), an optional vLLM~0.32.0 plugin (\texttt{bitexact.vllm\_plugin}) historically ran two modes at batch~128 (128 prompt + 128 output tokens, $T=0$, warm prefix cache, pinned pre-guard evaluation commit \texttt{4d0b080}): a quantized \texttt{int8} path reaching 548 / 14,640 / 33,463~tok/s at batches 1 / 32 / 128 on H800 for \texttt{Llama-3.2-1B} (97\% of batch-invariant vLLM at batch~128, with 0/576 and 0/48 mismatches across 14 chunked-prefill, prefix-cache, and preemption invariance runs), and a pre-guard plugin \texttt{exact} path reaching 14,183.2~tok/s (ratio $r_0 = 0.410$ vs.\ batch-invariant vLLM's 34,560.1~tok/s) on 1B and 3,773.2~tok/s ($r_0 = 0.353$ vs.\ 10,677.4~tok/s) on 8B. By design, the offline plugin omits \texttt{top\_k}/\texttt{top\_p}/penalties, HTTP \texttt{vllm serve}, and receipt/ledger emission.

For \texttt{exact} mode, however, formal Amdahl analysis under Assumption~M1 (GEMM plus epilogue scales as $P/9$ at fixed per-product kernel efficiency while non-GEMM time stays fixed) establishes a fundamental ceiling: with 22-bit activations ($a=3$ limbs) and 3-limb BF16 weights ($P = 9$ \texttt{int8}$\times$\texttt{int8} products per element), GEMM stages consume $f \in [0.729, 0.810]$ (1B) and $[0.813, 0.835]$ (8B) of kernel time against historical plugin \texttt{exact} ratios $r_0 = 0.410$ (1B) and $0.353$ (8B) at batch~128. Reaching parity via limb reduction alone would require $P \le P^*(f) = \frac{9(r_0 - (1-f))}{f} \in [1.72, 2.45]$ (1B) and $[1.85, 2.03]$ (8B), whereas a counting bound (Lemma~A13) proves $P \ge 3$ for any fixed data-independent per-element encoding $u_i(q_k)v_i(W_k)$ representing $|q| \le 2^{22}$ with \texttt{int8} operands (excluding data-adaptive per-block limb selection).

\section{Limitations and Scope}

We highlight five explicit boundaries of our current guarantees:
\begin{itemize}
  \item \textbf{Model shapes, GPU architectures, and storage footprint:} Exact mode currently verifies single-GPU 1B--8B Llama/Qwen2.5/Qwen3 checkpoints up to 4,096 positions (2,048 in standalone \texttt{int8}) on NVIDIA \texttt{sm\_89}/\texttt{sm\_90} GPUs and CPU; \texttt{sm\_70} (V100, where Triton~3.0 fails TTGIR compilation), Apple MPS, multi-GPU tensor parallelism, and MoE/70B models are not supported. Constants require roughly 3 bytes per BF16 weight plus sparse residuals and lookup tables ($\sim$4.8~GB for 1B).
  \item \textbf{Checked vs.\ unchecked overflow bounds:} Runtime flags catch output overflows ($|y| < 2^{62}$) and shift losses on \texttt{o\_proj}, \texttt{down\_proj}, and the LM head, while five bounds rely on validated model geometries rather than explicit runtime assertions: $K \le 52{,}593$ per linear, sparse residual count ($r < 2{,}048$), RMSNorm normalization scaling ($\gamma |x_i|/\mathrm{rms} < 2^{23}$ and shift $p \le 84$), \texttt{qkv\_proj}/\texttt{gate\_up\_proj} epilogues, and rational temperature logit scaling ($|\text{logits}| < 2^{63}/(2t_d)$).
  \item \textbf{Default verification signature and constants policy:} Zero-torch checks and \texttt{verify\_receipt} treat Ed25519 signatures and ledger signatures as opt-in unless \texttt{require\_signature=True} or \texttt{expected\_pubkey\_hex} is passed, and legacy \texttt{.pt} pickle constants remain enabled unless \texttt{allow\_legacy\_pickle=False} is set; cross-device identity holds for a shared \texttt{constants\_sha256}, while regenerating constants on untested hosts (e.g., ARM) requires digest verification.
  \item \textbf{Grammar constraints vs.\ parameter schemas:} \texttt{ToolCallConstraint} restricts JSON object structure and function names at decode time, but omits per-tool JSON Schema \texttt{parameters} from the token mask and \texttt{constraint\_sha256}.
  \item \textbf{Throughput trade-off:} Standalone eager \texttt{bitexact serve} targets verifiable endpoints, compliance ledgers, and dispute arbitration rather than high-concurrency chat serving; the faster offline \texttt{vllm\_plugin} omits \texttt{top\_k}/\texttt{top\_p} and cryptographic receipts.
\end{itemize}

\section{Conclusion}

BitExact LLM demonstrates that cross-hardware bitwise reproducibility in LLM inference can be enforced as a concrete engineering contract rather than an accidental property of a single GPU kernel. By combining lossless BF16 limb decomposition, order-free integer reductions, $\sim$2.5--3.7~KB RFC~6962 + optional Ed25519 receipts, single-pass prefill verification, and \texttt{bitexact.trace.v1} layer dispute arbitration, BitExact enables independent auditors to verify remote BF16 inference across heterogeneous accelerators and CPUs.

\bibliographystyle{plain}
\bibliography{references}

\end{document}